%% file: main.tex
\input{preamble.tex}

\input{figures/figstyle.tex}
\usepackage{latexml}
\usepackage{fontawesome5}  %

\newcommand{\bench}{RepairBench}
\newcommand{\tvalid}{t_{\mathrm{valid}}}

\newcommand{\papertitle}{Free a Few, Lock the Rest: Fast Rescheduling under Dense Plant Rules with LLM-Written Selectors}
\newcommand{\abstracttext}{When a disruption hits a factory, the schedule must be repaired within seconds, and the new schedule must respect
every plant rule, not only the classical job-shop constraints. We introduce \bench{}, a repair benchmark of 145 tasks
built on ten flexible job shops of 500 operations, each with 50 to 300 plant rules written in English, of 27 types
modelled on the rules of real industrial clients. Each task applies one disruption (a machine breakdown, a rush order
or a slowdown), and a rule checker is the only judge of feasibility. The classical right-shift repairs none
of the 145 tasks. We propose \textsc{Scoped Repair}, a large neighbourhood search in which a selector frees a small set
of operations (40 at first); the others keep their machine and their order but may still move in time, and CP-SAT re-solves the full
model under these locks. An LLM maps each rule to a solver template with its parameters and writes the selector once, without
seeing any task. On the \bench{} test tasks, \textsc{Scoped Repair} finds a valid schedule 7 times faster than CP-SAT on the
full model (median 3.8\,s against 27.9\,s on the runs both repair). It also repairs more runs (88\,\% against
73\,\%), most of all at 300 rules (65\,\% against 37\,\%), with almost the same makespan (0.25\,\% higher in the
median).}

\begin{document}

\iflatexml
\title{\papertitle}
\author{Marius Dragic\\ R\&D Department, Oplit\\ LIX, \'Ecole polytechnique\\ \texttt{marius@oplit.fr}
\and Alexandre Rio\\ R\&D Department, Oplit\\ \texttt{alexandre.rio@oplit.fr}
\and Ruben Ifrah\\ R\&D Department, Oplit\\ \texttt{ruben@oplit.fr}}
\date{December 2026}
\begin{center}
\includegraphics[height=26pt,alt={Oplit logo}]{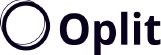}
\end{center}
\maketitle
\begin{abstract}
\abstracttext

Code and data: \url{https://github.com/Oplit-Official/RepairBench}
\end{abstract}
\else
\begin{tcolorbox}[colback=lightgray, colframe=lightgray, arc=8pt, boxrule=0pt,
  left=18pt, right=18pt, top=12pt, bottom=12pt, before upper={\setlength{\parindent}{0pt}}]
{\labelfont\scriptsize\color{darkgray}R\&D PREPRINT}\hfill\raisebox{-0.3\height}{\includegraphics[height=17pt]{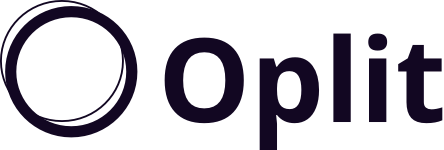}}\par
\vspace{12pt}
{\raggedright\mediumfont\fontsize{21}{26}\selectfont\color{inkblue} \papertitle\par}
\vspace{10pt}
{\footnotesize\color{black!85}%
\begin{tabular}[t]{@{}l@{}}Marius Dragic\textsuperscript{1,2}\\[-1pt]{\scriptsize\textcolor{primaryblue}{\texttt{marius@oplit.fr}}}\end{tabular}\hspace{2.4em}%
\begin{tabular}[t]{@{}l@{}}Alexandre Rio\textsuperscript{1}\\[-1pt]{\scriptsize\textcolor{primaryblue}{\texttt{alexandre.rio@oplit.fr}}}\end{tabular}\hspace{2.4em}%
\begin{tabular}[t]{@{}l@{}}Ruben Ifrah\textsuperscript{1}\\[-1pt]{\scriptsize\textcolor{primaryblue}{\texttt{ruben@oplit.fr}}}\end{tabular}\par}
\vspace{12pt}
{\labelfont\scriptsize\color{darkgray}ABSTRACT\par}
\vspace{3pt}
\begin{abstract}
\footnotesize
\abstracttext
\end{abstract}
\vspace{10pt}
{\scriptsize\color{darkgray}\textbf{Code and data:}\hspace{0.5em}\href{https://github.com/Oplit-Official/RepairBench}{\textcolor{primaryblue}{\faGithub\ \texttt{github.com/Oplit-Official/RepairBench}}}\par}
\vspace{4pt}
{\scriptsize\color{darkgray}\textsuperscript{1}R\&D Department, Oplit\hspace{1.4em}\textsuperscript{2}LIX, \'Ecole polytechnique\hfill December 2026\par}
\end{tcolorbox}
\fi

\begin{figure}[H]
\begin{figurebox}
\centering
\adjustbox{max width=\linewidth}{\includegraphics{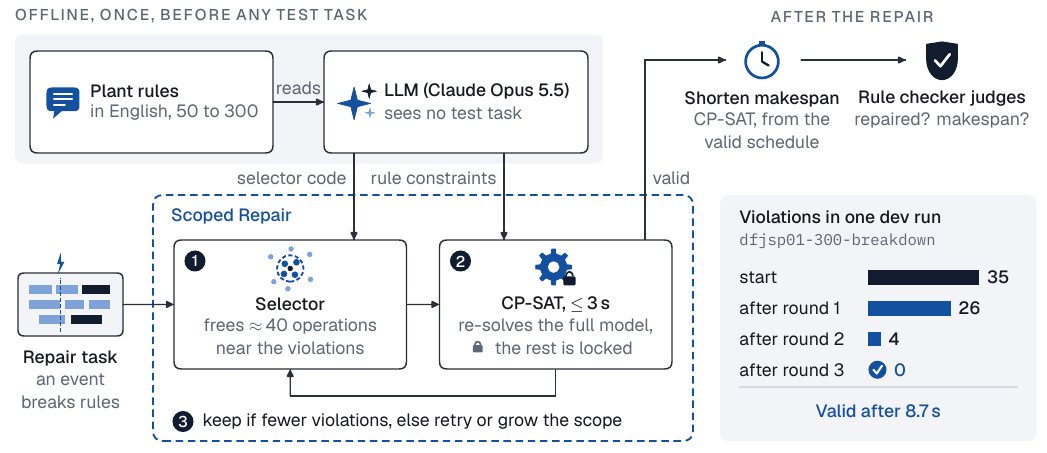}}
\end{figurebox}
\caption{Overview. Offline, once, an LLM reads the plant rules; it translates them into CP-SAT constraints and writes
the selector, without seeing any test task. Online, \textsc{Scoped Repair} alternates two steps until no rule is broken:
(1)~the selector frees about 40 operations near the violations; (2)~CP-SAT re-solves the full model for at most 3\,s,
every other operation keeping its machine and its order. (3)~The new schedule is kept if it has fewer violations.
CP-SAT then shortens the makespan, and the rule checker judges the result. Right panel: a real dev run (task
\texttt{dfjsp01-300-breakdown}): the violations that the method's own checker counts at the start and after each
round; the schedule is valid after 8.7\,s.}
\label{fig:overview}
\end{figure}

\section{Introduction}

A production schedule rarely survives the day. A machine breaks down, a customer moves an order forward, a machine
runs slower than planned. The planner must then \emph{repair} the schedule: change the part that has not started yet
so that the plant can go on. Two things make this hard in practice. First, the repair must be fast: the shop floor
waits for it. Second, the repaired schedule must respect all the rules of the plant: delivery commitments, machine
bans, forbidden changeovers, maintenance windows, waiting limits between operations, and many more. A real plant has
hundreds of such rules, written down by people, in their own words.

Classical repair strategies ignore these rules. The right-shift repair, for example, keeps every operation on its
machine and in its place, and only pushes operations later as the disruption requires
\citep{vieira2003,ouelhadj2009}. It is fast, but in our benchmark it leaves 1 to 57 hard violations per task. A constraint solver can take the rules into account, but on a model with hundreds of rules it is slow to find
even one valid schedule.

This paper makes three contributions (Figure~\ref{fig:overview}).

\textbf{1. A benchmark.} \bench{} has 145 repair tasks on ten flexible job shops (FJSP) of 500 operations, each
with up to 300 dense, tight plant rules. Every rule has an English sentence and a formal version (a rule type with
its parameters), which a rule checker evaluates. The checker is independent of the solver and is the only judge of a schedule: a
schedule counts as repaired only if it truly respects the rules. The right-shift repairs no task, and CP-SAT
\citep{cpsat} without the plant rules repairs none of the 145 tasks.

\textbf{2. A repair method.} \textsc{Scoped Repair} is a large neighbourhood search (LNS) \citep{shaw1998,pisinger2010}. At
each round, a \emph{selector} chooses a small set of operations, the \emph{scope}. The other operations keep their
machine and their order on that machine, but their start times stay free, so they can slide to make room. CP-SAT then
re-solves the full model of the task under these locks, for at most 3 seconds.

\textbf{3. A controlled use of an LLM.} An LLM translates each English rule into a solver template, and writes the
selector as Python code, once, from a prompt that contains no task data. On the test tasks, \textsc{Scoped Repair} with this
selector finds a valid schedule 7 times faster than CP-SAT on the full model and repairs more runs (88\,\% against
73\,\%).

\section{Related Work}

\textbf{Rescheduling.} Surveys of rescheduling separate when to repair from how to repair
\citep{vieira2003,ouelhadj2009}. They describe three repair strategies. The right-shift delays the operations that the
event pushes back and keeps the order on each machine; it is the fastest, but the makespan can grow. Partial
rescheduling changes only the operations that the event affects. Complete rescheduling solves the problem again: it
gives better schedules but takes longer. In planning, plan repair is likewise compared with replanning from scratch
\citep{fox2006}. The right-shift ignores plant rules, and it repairs no task of \bench{}. \textsc{Scoped Repair} is a form of
partial rescheduling. In our tasks, the frozen part (operations already started) is fixed; a repaired schedule breaks
no hard rule, and among repaired schedules, a lower makespan is better.

\textbf{Large neighbourhood search.} LNS alternates a destroy step (free part of the solution) and a repair step
(re-optimise it, often with constraint programming) \citep{shaw1998,pisinger2010}. In scheduling, randomized LNS with
time-window and resource-based neighbourhoods works well on cumulative problems \citep{godard2005}. In a classical
LNS the operations outside the neighbourhood keep their start times. \textsc{Scoped Repair} keeps only their machine and their
order, which leaves CP-SAT room to slide them.

\textbf{LLMs for optimisation.} LLMs translate natural-language problems into solver models
\citep{ramamonjison2023,ahmaditeshnizi2024}, and write or evolve heuristic code
\citep{romera2024,liu2024eoh,ye2024reevo}. We use both roles, but in a minimal way: the LLM maps each English
rule to one of 27 solver templates (one call per rule list), and writes one selector, with no search over programs
and no test data.

\textbf{Benchmarks.} FJSP benchmarks such as those of \citet{brandimarte1993} and \citet{behnke2012} contain the
machine and route constraints only. \bench{} adds dense plant rules on top of the largest FJSPLib instances, written
both in English and in a formal form (a rule type with its parameters).

\section{The \bench{} Benchmark}

\subsection{What a task is: an example}

Take task \texttt{dfjsp01-050-rush}.
\begin{enumerate}
\item The plant is instance \texttt{dfjsp01}: 100 jobs of 5 operations each, 20 machines, and 50 plant rules (40 hard,
10 soft). Each operation can run on several machines, with a processing time per machine.
\item The reference schedule $S^*$ ends at time 404 and breaks none of the 50 rules.
\item At time $t_0 = 162$ an event arrives: job J29 becomes a rush order and must be complete by time 271.
\item Every operation that started before $t_0$ in $S^*$ is \emph{frozen}: it keeps its machine and its start. Here
219 of the 500 operations are frozen.
\item The task gives the \emph{disrupted schedule}: $S^*$ with the event applied by a right-shift. It still ends at
404, but the rule checker finds 3 hard violations: the last three operations of J29 end after 271.
\item A method must return a schedule with no hard violation. Among such schedules, a lower makespan is better.
\end{enumerate}
In general, a task has one event (a breakdown with a downtime window, a rush order, or a slowdown that lengthens the
processing times of one machine), the frozen part, the rules, the disrupted schedule and the rule checker's verdict on~it.
In 17 tasks, a few plant rules are removed (step~4 below); the task lists them.

\subsection{The judge: a rule checker}

\begin{figure}[H]
\begin{figurebox}
\centering
\adjustbox{max width=\linewidth}{\includegraphics{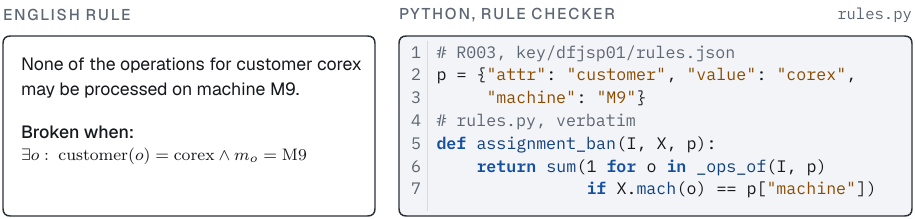}}
\end{figurebox}
\caption{Rule R003 of \texttt{dfjsp01}: its English sentence, the condition under which it is broken, and its type,
its true parameters and the check of that type, quoted from \texttt{rules.py}. The check counts the operations that
break the rule; R003 is broken when the count is positive.}
\label{fig:r003}
\end{figure}

Each rule of the benchmark is given twice: as an English sentence, and as a rule type with its parameters, which the
rule checker evaluates (Figure~\ref{fig:r003} shows rule R003 of \texttt{dfjsp01}). The checker has one pure function per
rule type, in file \texttt{repairbench/rules.py} of the benchmark repository: it takes the instance, the schedule and the parameters of
one rule, and returns a count of violations (the operations, pairs or shifts that break the rule). Each function has 1 to 5
lines of standard-library Python; Appendix~\ref{app:rules} states each of them as a formula. A rule is
broken when its count is positive.
We judge schedules with this checker, not with a solver model, for two
reasons: each check is a few lines that one can read against its English sentence, while a solver model of the same rule
is longer, and the judge must not depend on the solver model of any method.

The checker works in three layers: (i)~base FJSP checks: each operation once, on an eligible machine, with integer
times, its processing time (after any slowdown), after its job predecessor, no overlap on a machine, no negative start;
(ii)~task checks: the frozen operations keep their machine and their start, no other operation starts before $t_0$,
and the event rule (downtime or rush deadline) holds; (iii)~the plant rules of the task (\texttt{repairbench/checker.py}).
It returns the ids of the hard and soft rules that the schedule breaks. Base, task and event rules are hard. A
schedule is \emph{repaired} when it breaks no hard rule.

\subsection{How the benchmark was built}

\begin{figure}[H]
\begin{figurebox}
\centering
\adjustbox{max width=\linewidth}{\includegraphics{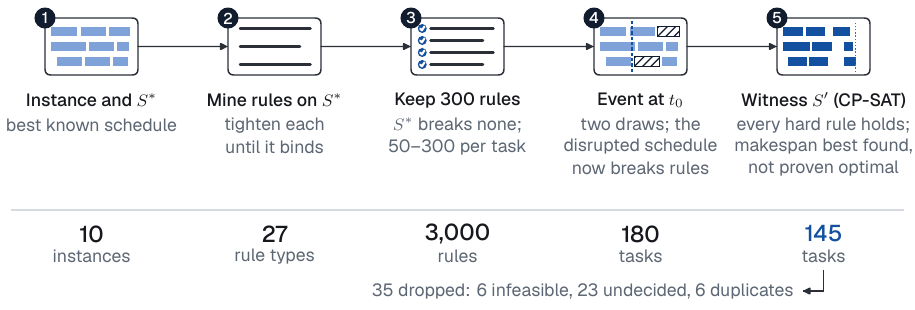}}
\end{figurebox}
\caption{How each task was built, in five steps. Rules are mined on the reference schedule $S^*$ and tightened
until $S^*$ just satisfies them. An event then disrupts $S^*$. CP-SAT searches for a repair, and the task is released
only if the rule checker accepts the repair found, the witness $S'$. In the small schedules, hatched operations break a
rule, the dashed line is the event time $t_0$, and the dotted line is the makespan of $S'$.}
\label{fig:build}
\end{figure}

Figure~\ref{fig:build} shows the five steps.

\textbf{1. Instances and reference schedules.} We select large instances from classic benchmarks. In FJSPLib, only the family of
\citet{behnke2012} has instances with more than 400 operations, and we use ten of them. Each has 100 jobs of 5
operations, so 500 operations. One instance has 20 machines, four have 40 and five have 60. Each operation can run on
several machines: 6.5 to 19.5 on average, depending on the instance. The reference schedule $S^*$ of an instance is
the best schedule published for it, from the supplement of \citet{albrecht2026}. Its makespan is 384 to 415. On four
instances, this makespan equals the published lower bound, so $S^*$ is optimal. On the other six, $S^*$ is the best
known schedule, but it is not proven optimal.

\begin{figure}[H]
\begin{figurebox}
\centering
\adjustbox{max width=\linewidth}{\includegraphics{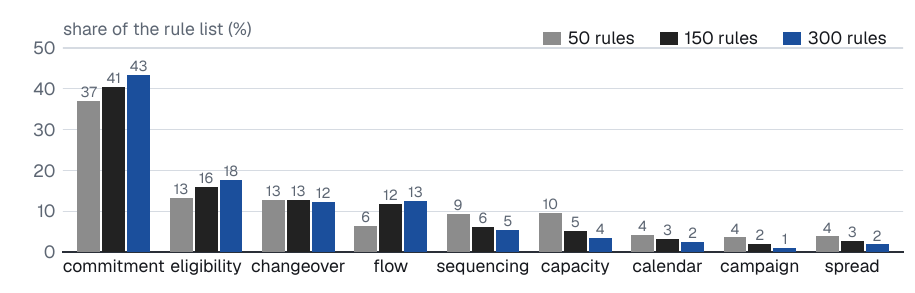}}
\end{figurebox}
\caption{Kinds of plant rules in the 50-, 150- and 300-rule lists, over the ten instances. Commitments are deadlines, releases, windows
and completion orders; flow rules bound the wait between two operations of a job.}
\label{fig:rules}
\end{figure}

\textbf{2. Mining rules.} To turn each instance into a plant with its own operating rules, we mine a rule set that $S^*$ satisfies. Each job gets invented attributes (colour, material, family, customer, crew, priority), and
each machine a line and a zone, drawn from a fixed seed before $S^*$ is read. A rule miner proposes candidate rules
that $S^*$ satisfies, from 27 rule types in 9 kinds (Figure~\ref{fig:rules}; Appendix~\ref{app:rules} gives one example of each type). We modelled these types on rules
that real industrial clients state (delivery commitments, machine bans, changeovers, waiting limits, maintenance
windows, campaigns); the attributes and parameters are synthetic. Each candidate is then
\emph{tightened} on $S^*$: its parameter is moved until $S^*$ just satisfies it (for a deadline, a slack of at most
2\,\% of the makespan). A candidate is kept only if it actually forbids schedules: the schedule built by CP-SAT without the
plant rules breaks it, or more than half of 30 random schedules do. A rule that any schedule meets by chance would
not make a repair harder.

\textbf{3. Selecting 300 rules.} Each kept rule is written for the rule checker and checked: 0 violations on $S^*$. A greedy
order then builds one list of 300 rules per instance, with caps per type (at most 12\,\%) and a balance between
kinds. Its first 50, its first 150 and all 300 rules give three rule lists per instance; we write ``50 rules'', ``150 rules''
and ``300 rules''. Exactly 20\,\% of each list is soft (weight 1, 2 or 5
per violation). Over the 3,000 rules of the 300-rule lists, a schedule built by CP-SAT without the plant rules breaks 2,232.

\textbf{4. Events.} We generated the events twice, with two different random seeds; we call each generation a
\emph{draw}. In each draw, every instance gets a breakdown, a rush order and a slowdown, applied with each of the three rule lists:
10 instances $\times$ 2 draws $\times$ 3 events $\times$ 3 rule lists give 180 candidate tasks. The event time $t_0$ is
chosen at random between 30\,\% and 50\,\% of the makespan of $S^*$. A rush deadline is never earlier than the \emph{job-alone bound}: the time at which the job would
end if it were alone in the plant from $t_0$, each operation on its fastest machine with no wait. No repair can
finish the job earlier. In the first draw, the deadline could equal this bound, which leaves the job no slack. So we later
added a margin of 10\,\% of (bound $-\,t_0$): to all rush tasks of the second draw, and to the first-draw rush tasks
that had no witness. Then CP-SAT tries to repair each task in up to two stages. Stage~A (120\,s, and 600\,s more in the first
draw if needed) searches for a repair that misses as few delivery deadlines as possible (job deadlines, class
deadlines and the ends of class windows). Each deadline it misses becomes a soft rule in that task, with a cost of 1
per time unit late. The rush deadline itself is never softened.
Stage~B (240\,s) runs only when stage~A finds no repair: CP-SAT may also remove hard plant rules, at most 10\,\% of
the rules, as few as it can. 17 released tasks have removed rules: 53 rules in all, 1 to 18 per task, and 14 of these
tasks have 300 rules. The rule checker does not judge a removed rule. CP-SAT proved these numbers to be the smallest
possible on few tasks (2 for softened deadlines, 4 for removed rules); on the others, a repair that keeps more rules hard may exist.

\textbf{5. Witnesses.} A task is released only if CP-SAT found a repair that the rule checker accepts. This repair, the
\emph{witness} $S'$, proves that the task can be repaired. Its makespan is the best found, not a proven optimum; it
is a median 11.1\,\% above that of $S^*$. 145 tasks are released: 54, 49 and 42 with 50, 150 and 300 rules, respectively. Of the 35
candidates not released, 6 were proved infeasible (even with 10\,\% of the rules removed), 23 stayed undecided, and 6
were dropped because their event repeated a first-draw breakdown almost exactly.

\begin{table}[t]
\centering
\small
\setlength{\tabcolsep}{4pt}
\begin{tabular}{@{}lccc@{}}
\toprule
 & \multicolumn{3}{c}{rules per task} \\
\cmidrule(l){2-4}
 & 50 & 150 & 300 \\
\midrule
hard / soft rules & 40 / 10 & 120 / 30 & 240 / 60 \\
released tasks (of 60) & 54 & 49 & 42 \\
\quad development + test & 12 + 42 & 11 + 38 & 11 + 31 \\
\quad with rules removed & 0 & 3 & 14 \\
hard violations per task & 5 (1--34) & 17 (1--57) & 29 (3--53) \\
\bottomrule
\end{tabular}
\caption{\bench{} at a glance: the 145 released tasks (34 development, 111 test). Ten instances of 500 operations (100 jobs of 5 operations);
in each task, 151 to 280 operations are frozen (median 220). Hard violations: the sum, over the hard rules, of the
counts their checks return on the disrupted schedule of a task (Section~3), median (range).}
\label{tab:bench}
\end{table}

\subsection{Difficulty and split}

Table~\ref{tab:bench} summarises the released tasks. The disrupted schedule has 1 to 57 hard violations (median
15), and the number grows with the number of rules. To test how hard the tasks are, we gave CP-SAT
a model with every rule hard, built from the true rule parameters of the generator, and the disrupted schedule as a
warm start (a CP-SAT \emph{hint}). In 120\,s, it repairs only 54 of the 145 tasks (47 without the warm start), and 13
of the 42 tasks with 300 rules. The warm start helps little: the disrupted schedule breaks rules, so it is not a solution of this model. The penalised
model (\ref{eq:obj}) that our methods use avoids this problem: a broken rule only adds a cost, so the disrupted
schedule is a solution, and the search can start from it. We split by instance: \texttt{dfjsp01} and \texttt{dfjsp02} form the development set (34 tasks);
the other eight instances form the test set (111 tasks).

\section{\textsc{Scoped Repair}}

\subsection{The CP-SAT model}

For each task we build one CP-SAT model, once. It holds the FJSP (one optional interval per operation and eligible
machine, route order, no overlap), the frozen part, the event, and the hard plant rules translated by the LLM
(next subsection). A schedule that breaks a rule must still be a solution, so that every round starts from a
solution. We therefore penalise broken rules instead of forbidding them. A deadline, release or window rule $r$ gets
a lateness variable $\ell_r \ge 0$ (its operations may end up to $\ell_r$ after the deadline). Any other rule $r$ gets
a literal $k_r$; its constraints hold only when $k_r$ is true. The objective is
\begin{equation}
\min\; W\Big(\sum_{r \in \mathcal{T}} \ell_r + \sum_{r \notin \mathcal{T}} (1-k_r)\Big) + C_{\max},
\label{eq:obj}
\end{equation}
where $\mathcal{T}$ is the set of time rules, $C_{\max}$ the makespan, and $W = H+1$ with $H$ the horizon (twice the
makespan of the disrupted schedule). Since $W$ exceeds any makespan, CP-SAT first removes violations, then shortens
the schedule. The lateness term tells CP-SAT how far a job is from its deadline, not just whether it is~late.

\subsection{The repair loop}

\begin{algorithm}[t]
\caption{\textsc{Scoped Repair}}
\label{alg:scoped}
\begin{algorithmic}[1]
\STATE $S \leftarrow$ right-shift of the disrupted schedule; $k \leftarrow 40$
\WHILE{$S$ breaks a rule and time is left}
  \STATE $P \leftarrow \textsc{Select}(S, \text{violations}(S), k)$ \COMMENT{the scope}
  \STATE lock every free operation $o \notin P$: machine of $o$ fixed; order kept among locked operations
  \STATE $S' \leftarrow$ CP-SAT on model (\ref{eq:obj}) with the locks, warm start $S$, at most 3\,s, stop at penalty 0
  \IF{penalty$(S') <$ penalty$(S)$}
    \STATE $S \leftarrow S'$
  \ELSE
    \STATE retry once with another scope, then $k \leftarrow 1.5k$ (all free operations above 80\,\%)
  \ENDIF
\ENDWHILE
\STATE CP-SAT on the full model, warm start = disrupted schedule, $C_{\max} \le C_{\max}(S)$, until the budget ends
\end{algorithmic}
\end{algorithm}

Algorithm~\ref{alg:scoped} gives the loop. Three details matter.

\begin{figure}[H]
\begin{figurebox}
\centering
\adjustbox{max width=\linewidth}{\includegraphics{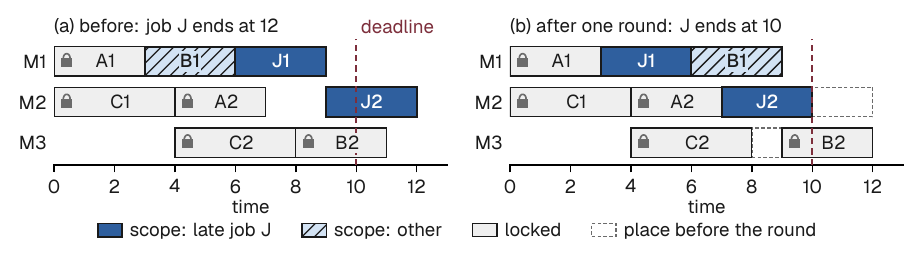}}
\end{figurebox}
\caption{One round of \textsc{Scoped Repair} on a toy schedule. (a)~Job J (dark) ends at 12, after its deadline 10. The
scope holds J1, J2 and B1 (hatched); every other operation is locked (grey). (b)~CP-SAT swaps J1 and B1; J now ends
at 10. The locked operation B2 starts later because B1 ends later, but it keeps its machine and its place after C2.}
\label{fig:scope}
\end{figure}

\textbf{Locked operations.} A locked operation keeps its machine and its order among the
locked operations of that machine (temporary precedence constraints). Its start time is free. Figure~\ref{fig:scope}
shows why this matters on a small example. Job J ends at 12 but must end by 10. The scope holds J's two operations
and B1, the operation just ahead of J1 on machine M1. CP-SAT swaps J1 and B1, so J ends at 10. The locked operation
B2 must now wait for B1: it slides later, but stays on M3 after C2. In a classical LNS, B2's start would be fixed,
and the round would fail.

\textbf{Warm start.} Before the first round, we turn the right-shift schedule into a complete
solution of the model, in about 0.2\,s. Each round then starts from a solution, not from scratch.

\textbf{Scope growth.} Each round has a time limit of 3\,s. After a failed round, the loop tries once more with
another scope of the same size, then multiplies $k$ by 1.5. If a round finds no solution at all, the limit of the
next rounds doubles, up to 12\,s. Above 80\,\% of the free operations, the round is the full model and runs until
the budget ends.

\subsection{The LLM-written selector}

The LLM receives a prompt that describes the problem class, the 27 rule types with
their parameters, the repair loop, and the data the function can read (the free operations, eligible machines,
attributes, rules, current schedule and violations). It must return \texttt{select\_scope(env, S, viol, k, rng)} in
Python, with the standard library only, running in under 50\,ms. The prompt contains no task data. The first version
was then revised once: the LLM received its own code and an aggregate trace of its rounds on development
tasks (penalty and scope size per round, which rule types stalled), and returned a new version (867 lines). This
second version is the one we evaluate. Neither version was edited by hand. The code has its own case for each of the 27 rule types:
for a late job it adds the operations ahead of it on its machines; for a machine ban it adds the operations on the
machines it may move to; and it changes the cut after a failed round. Appendix~\ref{app:selectors}
describes~it.

\subsection{Rule translation}

The CP-SAT model needs the rule parameters. An LLM reads the English sentences of the hard rules of one rule list
(one instance, 50, 150 or 300 rules), and maps each to one of the 27 solver templates with its parameters. Of the 4,000 hard rule sentences
translated, 3,765 (94.1\,\%) received the exact template and parameters; every error is a wrong template. All
methods in our experiments use the same translations, so translation errors affect them alike. The rule checker, which
reads the true rules, still judges every schedule.

\section{Experimental Setup}

\textbf{Protocol.} All design choices were made on development tasks only. The methods were frozen before any test
run; 77 of the 111 test tasks were generated after this freeze.

\textbf{Methods.} All methods start from the disrupted schedule, read only the task files and the LLM's translations,
and never see the witnesses or the true rule parameters.
\begin{itemize}
\item \textsc{Scoped Repair}: Algorithm~\ref{alg:scoped} with the LLM-written selector.
\item \emph{CP-SAT}: the full model (\ref{eq:obj}), warm start = disrupted schedule, for the whole budget. This is the
reference: it shares the model with \textsc{Scoped Repair}.
\item \emph{CP-SAT (heur.)}: the same, with the warm start given by a repair heuristic written by the LLM, run for 20\,s.
\item \emph{Standard LNS}: violation-centred neighbourhoods; operations outside the neighbourhood keep their machine
and their start.
\item \emph{SA}: simulated annealing \citep{kirkpatrick1983} over machine assignments and priorities, with a
schedule builder; cost = $100\times$ violations + makespan; 8 chains.
\end{itemize}

\textbf{Budget and hardware.} Each run has 120\,s of wall-clock time from the start of the method, model building
included, and 8 CP-SAT workers (8 chains for SA). Runs were made on an AMD Ryzen 9 7950X3D with 125\,GB of RAM under Ubuntu
24.04, two runs side by side, each pinned to 8 logical CPUs. No memory limit was set. Software: Python 3.13,
OR-Tools 9.15.6755. Seeds 0, 1 and 2 set the CP-SAT seed and the selector's random generator: 333 runs per method on the test set.

\textbf{LLM.} All calls used \texttt{claude-opus-5-5} through the Claude Code command line in print mode, with
reasoning effort \emph{high}, no tools, a fixed one-line system prompt, and default decoding. The selector
was written on 2026-11-06, before the methods were frozen. The four prompts
(selector, its revision, repair heuristic, rule translation) are in the benchmark repository (folder
\texttt{prompts/}).

\textbf{Measures.} \emph{Repaired}: the rule checker finds no hard violation in the returned schedule. $\tvalid$: time from
the start of the method to its first schedule without violations, counted for repaired runs. \emph{Makespan}:
compared only on runs that both methods repair. We pair runs by task and seed, and report counts first. As a guide we
add a Wilcoxon signed-rank test on paired differences and an exact sign test on runs repaired by only one method.
The unit of analysis is the (task, seed) run; runs of one task are correlated, so these $p$-values are optimistic.

\section{Results}

\begin{figure}[t]
\begin{figurebox}
\centering
\adjustbox{max width=\linewidth}{\includegraphics{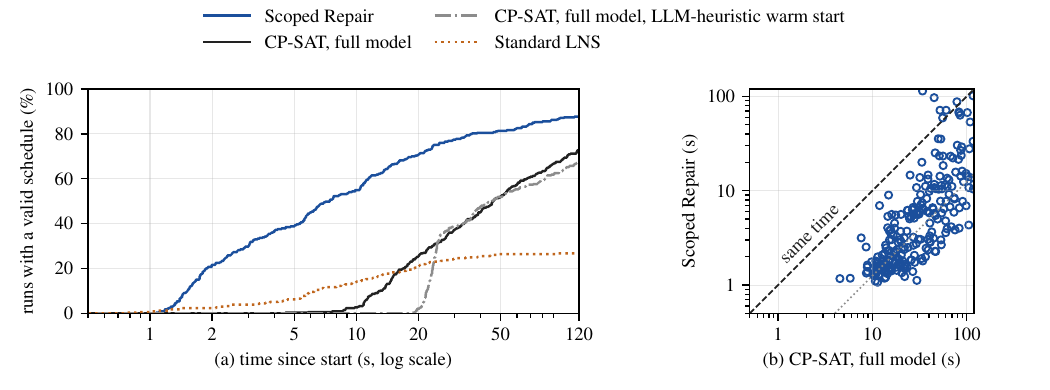}}
\end{figurebox}
\caption{Time to the first valid schedule on the test set. (a)~Share of the 333 runs of each method (111 tasks
$\times$ 3 seeds) that have a valid schedule (accepted by the rule checker at the end) after a given time. (b)~The
236 runs repaired by both \textsc{Scoped Repair} and CP-SAT on the full model: one point per task and
seed. Points below the dashed line are faster
with \textsc{Scoped Repair}; the dotted line marks 8 times faster.}
\label{fig:time}
\end{figure}

\begin{figure}[t]
\begin{figurebox}
\centering
\adjustbox{max width=\linewidth}{\includegraphics{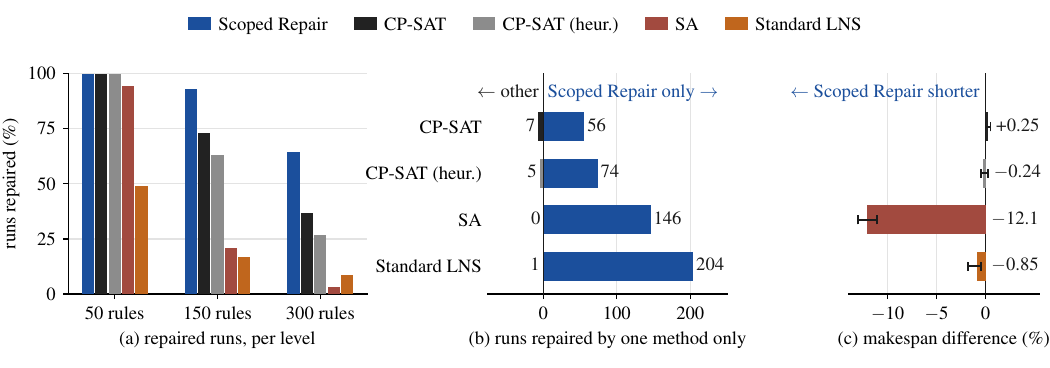}}
\end{figurebox}
\caption{Results on the test set (111 tasks $\times$ 3 seeds). (a)~Share of runs repaired, by number of rules per task.
(b)~\textsc{Scoped Repair} against each other method: runs that only \textsc{Scoped Repair} repairs (right) and runs that
only the other method repairs (left). (c)~Makespan of \textsc{Scoped Repair} relative to each other method, on the runs
both repair: median (bar) and 95\,\% confidence interval (bootstrap over tasks); below 0, \textsc{Scoped Repair} is shorter.}
\label{fig:results}
\end{figure}

We report and summarize the results of \textsc{Scoped Repair} on the \bench{} benchmark, detailed in Tables~\ref{tab:main} and~\ref{tab:paired} (Appendix~\ref{app:paired}) and Figures~\ref{fig:time} and~\ref{fig:results}
(test set of 111 tasks with 3 seeds per task).

\begin{table}[t]
\centering
\small
\setlength{\tabcolsep}{3.2pt}
\begin{tabular}{lcccccc}
\toprule
 & \multicolumn{4}{c}{repaired runs} & median & median \\
\cmidrule(lr){2-5}
method & all & 50 & 150 & 300 & $\tvalid$ (s) & $C_{\max}$ \\
\midrule
\textsc{Scoped Repair} & \textbf{292} & 126 & \textbf{106} & \textbf{60} & \textbf{5.8} & 423 \\
CP-SAT         & 243 & 126 & 83 & 34 & 29.4 & 418 \\
CP-SAT (heur.) & 223 & 126 & 72 & 25 & 25.3 & 420 \\
Standard LNS   & 89 & 62 & 19 & 8 & 9.5 & 424 \\
SA             & 146 & 119 & 24 & 3 & -- & 474.5 \\
\midrule
runs           & 333 & 126 & 114 & 93 & & \\
\bottomrule
\end{tabular}
\caption{Test set, 111 tasks $\times$ 3 seeds. Repaired: the rule checker accepts the final schedule; columns 50,
150 and 300: tasks with that many rules. $\tvalid$: median over
the repaired runs of each method. $C_{\max}$: median makespan of the repaired runs. SA records no $\tvalid$.}
\label{tab:main}
\end{table}

\textbf{\textsc{Scoped Repair} is 7 times faster than CP-SAT.} On the 236 runs that both repair, \textsc{Scoped Repair} with the LLM
selector finds its first valid schedule after a median of 3.8\,s, against 27.9\,s for CP-SAT on the same model. It is
faster on 230 of the 236 runs (Figure~\ref{fig:time}b). The gap holds for each number of rules: median 1.8\,s against
17.0\,s with 50 rules, 7.1\,s against 49.2\,s with 150 rules, and 20.0\,s against 62.2\,s with 300 rules. After
10\,s, 183 of the 333 scoped runs have a valid schedule, against 9 for CP-SAT (Figure~\ref{fig:time}a).

\textbf{It also repairs more runs, with almost the same makespan.} \textsc{Scoped Repair} repairs 292 of the 333 runs
(88\,\%) and CP-SAT 243 (73\,\%); 56 runs are repaired only by \textsc{Scoped Repair} and 7 only by CP-SAT
($p < 0.001$). On the 236 runs both repair, the makespan of \textsc{Scoped Repair} is lower in 89, equal in 17 and higher in
130; the median difference is $+1$, that is 0.25\,\% ($p = 0.003$). The speed costs little quality.

\textbf{Other baselines.} Against CP-SAT with the heuristic warm start, \textsc{Scoped Repair} repairs 74 more runs and 5
fewer, with about the same makespan (median difference $-1$, $p = 0.31$). The standard LNS repairs only 89 runs. The
difference is the lock: in the standard LNS, the operations outside the neighbourhood keep their start time, so they
cannot slide to make room for the freed operations. On tasks this dense, there is rarely enough room without such
moves. SA repairs 146 runs; on all 146, \textsc{Scoped Repair} also repairs the run, with a shorter makespan (median
difference 56, that is 12\,\%).

\textbf{With more rules, the gap grows.} With 50 rules, \textsc{Scoped Repair} and both CP-SAT baselines repair all 126
runs. With 150 rules, \textsc{Scoped Repair} repairs 93\,\% of the runs and CP-SAT 73\,\%; with 300 rules, 65\,\% and
37\,\% (Figure~\ref{fig:results}a). \textsc{Scoped Repair} repairs many runs that CP-SAT misses, and the reverse is rare
(Figure~\ref{fig:results}b). Its makespan is almost the same as that of CP-SAT, and much shorter than that of SA
(Figure~\ref{fig:results}c). The three seeds give the same picture.

\section{Discussion and Future Work}

\textbf{Why does \textsc{Scoped Repair} work?} Most disrupted schedules break a few rules, each involving few operations. A
full-model solve works on the whole schedule; a scoped round works on 40 to 80 operations, starts from a complete
solution, and stops at the first schedule without violations. On the test set, 110 of the 292 repaired runs were
repaired by the first round, and 206 within three rounds. Small scopes are enough because the locked operations keep
only their machine and their order, not their start: the rest of the schedule can still make room.

\textbf{What does the LLM bring?} A selector for all 27 rule types, with no person writing it. It is written once per problem class, not per task, so its cost (two calls of a few minutes) does not
enter the repair time. We kept the role of the LLM minimal on purpose: one prompt, one revision, no search over
programs. Future work will study two extensions: an evolutionary search over selectors
\citep{romera2024,liu2024eoh,ye2024reevo}, and an LLM that writes the CP-SAT model of each task directly from its
English rules, online, to improve the repair objective.

\textbf{Limits of the benchmark.} All instances come from one family. A task is released only if CP-SAT found a
witness, and on 17 tasks rules were removed until it did; this favours CP-SAT-based methods. The 50-rule tasks are
easy for three methods (126 of 126 runs). The rules come from templates, and were tightened on $S^*$; a plant would not state 300 rules this tight. The
softened commitments are not proven unreachable, and the removed rules are not proven necessary: CP-SAT found no
repair keeping them within its time limit.

\section{Conclusion}

We introduced \bench{}, a repair benchmark with dense plant rules judged by a rule checker, and \textsc{Scoped Repair},
an LNS that locks the machine and the order of the operations outside a small scope but leaves their start times
free. With a selector written once by an LLM, \textsc{Scoped Repair} finds a valid schedule 7 times faster than CP-SAT on the
full model and repairs more runs (88\,\% against 73\,\%), most of all with 300 rules, with almost the same makespan.

\bigskip

\noindent\textbf{Availability.} The benchmark (instances, rules, tasks, rule checker) is available at
\url{https://github.com/Oplit-Official/RepairBench}.

\renewcommand{\bibfont}{\fontsize{9.5}{11.6}\selectfont}
\setlength{\bibsep}{2pt plus 1pt}
\bibliographystyle{plainnat}
\bibliography{refs}

\clearpage
\appendix
\section{Examples of Plant Rules}
\label{app:rules}

Table~\ref{tab:ruleex} gives one rule of each of the 27 types, grouped by kind as in Figure~\ref{fig:rules}. Each
sentence is copied as it is from the released rule files; it is the only form of the rule that a method reads. The
rules use invented attributes: the colour, material, family, customer, crew and priority of a job, and the line and
zone of a machine.

\begin{table}[H]
\centering
\footnotesize
\setlength{\tabcolsep}{3pt}
\renewcommand{\arraystretch}{0.95}
\adjustbox{max width=\linewidth}{%
\begin{tabular}{@{}l>{\raggedright\arraybackslash}p{10cm}l@{}}
\toprule
\textbf{Type} & \textbf{Example: the English sentence of the rule} & \textbf{Rule} \\
\midrule
\multicolumn{3}{@{}l}{\textit{Commitment}} \\
\quad\texttt{class\_deadline} & All green operations must be finished by time 374. & \texttt{dfjsp01/R018} \\
\quad\texttt{class\_release} & None of the plastic operations may start before time 20. & \texttt{dfjsp01/R050} \\
\quad\texttt{class\_window} & All operations for customer elco must run within the time window [39, 323]. & \texttt{dfjsp01/R006} \\
\quad\texttt{job\_deadline} & Job J15 must be completed by time 378. & \texttt{dfjsp01/R015} \\
\quad\texttt{job\_release} & Job J92 cannot start before time 321. & \texttt{dfjsp01/R021} \\
\quad\texttt{job\_completion\_order} & Job J17 must be completed strictly before job J7 is completed. & \texttt{dfjsp01/R013} \\
\quad\texttt{group\_completion\_order} & Each of jobs J24, J82 and J99 must be completed strictly before any of jobs J79, J89 and J9 is completed. & \texttt{dfjsp01/R012} \\
\quad\texttt{group\_start\_order} & Each of jobs J4, J6 and J83 must start its first operation strictly before any of jobs J45, J57 and J74 starts. & \texttt{dfjsp01/R017} \\
\addlinespace[2pt]
\multicolumn{3}{@{}l}{\textit{Eligibility}} \\
\quad\texttt{assignment\_ban} & None of the operations for customer corex may be processed on machine M9. & \texttt{dfjsp01/R003} \\
\quad\texttt{group\_assignment\_ban} & No operation of jobs J36, J76 and J84 may be processed on machine M1. & \texttt{dfjsp01/R010} \\
\quad\texttt{dedicated\_machine} & Machine M15 is reserved for alu operations: no other operation may run on it. & \texttt{dfjsp06/R062} \\
\addlinespace[2pt]
\multicolumn{3}{@{}l}{\textit{Changeover}} \\
\quad\texttt{forbidden\_transition} & On machine M1, one of the steel operations may never be immediately followed by one of the alu operations. & \texttt{dfjsp01/R004} \\
\quad\texttt{family\_setup} & On machine M25, a changeover between two consecutive operations with different family needs at least 2 time units of idle time. & \texttt{dfjsp02/R004} \\
\quad\texttt{max\_changes} & On machine M19, the material may change at most 10 times between consecutive operations. & \texttt{dfjsp01/R002} \\
\addlinespace[2pt]
\multicolumn{3}{@{}l}{\textit{Flow}} \\
\quad\texttt{job\_max\_wait} & Job J19 is perishable: between two consecutive operations of the job, it may wait at most 8 time units. & \texttt{dfjsp01/R016} \\
\quad\texttt{job\_min\_gap} & Job J95 needs curing between stages: each of its operations may start only 4 time units or more after the previous operation of the job has ended. & \texttt{dfjsp01/R041} \\
\addlinespace[2pt]
\multicolumn{3}{@{}l}{\textit{Sequencing}} \\
\quad\texttt{class\_order\_machine} & On machine M3, every one of the operations for customer bolt must start before any of the operations for customer corex. & \texttt{dfjsp01/R014} \\
\quad\texttt{conditional\_class\_order} & If an operation has customer acme and crew crewB, it must start before every operation with customer bolt when both are processed on machine M0. & \texttt{dfjsp01/R038} \\
\quad\texttt{group\_order\_machine} & On machine M0, every operation of jobs J13, J20 and J79 must start before any operation of jobs J27, J29 and J8. & \texttt{dfjsp01/R031} \\
\addlinespace[2pt]
\multicolumn{3}{@{}l}{\textit{Capacity}} \\
\quad\texttt{shift\_start\_cap} & At most 31 of the red operations may start within the same shift (shifts last 50 time units). & \texttt{dfjsp01/R026} \\
\quad\texttt{shift\_load} & Within any single shift (shifts last 50 time units), the operations that start on machine M1 may total at most 60 time units of processing. & \texttt{dfjsp01/R007} \\
\quad\texttt{wip\_cap} & At most 6 of the plastic operations may be in progress at the same time. & \texttt{dfjsp01/R022} \\
\quad\texttt{group\_no\_overlap} & Operation 4 of job J36, operation 4 of job J44, operation 4 of job J78, operation 5 of job J86 share one operator: no two of them may run at the same time. & \texttt{dfjsp01/R032} \\
\addlinespace[2pt]
\multicolumn{3}{@{}l}{\textit{Calendar}} \\
\quad\texttt{machine\_downtime} & Machine M2 is down for maintenance during [348, 403): no operation may run on it then. & \texttt{dfjsp01/R005} \\
\addlinespace[2pt]
\multicolumn{3}{@{}l}{\textit{Campaign}} \\
\quad\texttt{campaign} & On machine M3, the white operations must form one campaign: they run back to back, with no other operation in between. & \texttt{dfjsp08/R023} \\
\quad\texttt{job\_group\_block} & On machine M11, the operations of jobs J25, J47, J7 and J71 must run as one block: no operation of another job may be processed between two of them. & \texttt{dfjsp01/R030} \\
\addlinespace[2pt]
\multicolumn{3}{@{}l}{\textit{Spread}} \\
\quad\texttt{machine\_spread} & The operations for customer dyna may use at most 18 different machines. & \texttt{dfjsp01/R008} \\
\bottomrule
\end{tabular}}
\caption{One plant rule of each of the 27 types, grouped by kind (in italics); all are hard rules of level 300.
Example: the sentence exactly as in the released files. Rule: the instance and the rule identifier.}
\label{tab:ruleex}
\end{table}

Table~\ref{tab:ruleformulas} states, for each type, when its check in \texttt{repairbench/rules.py} counts a
violation. A rule is broken when this count is positive. The file is the reference; the table restates it. We
tested the table against the file: each formula was written again as its own Python function, and both were run on
the 900 rules of \texttt{dfjsp01}, \texttt{dfjsp03} and \texttt{dfjsp10} (all 27 types) and on 745 schedules (25
disrupted and witness schedules, 120 random schedules and 600 small changes of the disrupted and witness schedules). In
all 223,500 cases, the table and the file agree on whether the rule is broken.

\begin{table}[H]
\centering
\small
\adjustbox{max width=\linewidth}{%
\begin{tabular}{@{}ll@{}}
\toprule
\textbf{Type} & \textbf{The rule is broken when} \\
\midrule
\texttt{job\_deadline}, \texttt{class\_deadline} & $\exists o \in O:\ e_o > d$ \\
\texttt{job\_release}, \texttt{class\_release} & $\exists o \in O:\ s_o < r$ \\
\texttt{class\_window} & $\exists o \in O:\ s_o < t_1 \vee e_o > t_2$ \\
\texttt{machine\_downtime} & $\exists o \in \mathrm{seq}_M:\ s_o < t_2 \wedge e_o > t_1$ \\
\texttt{shift\_load} & $\exists q:\ \sum_{o \in \mathrm{seq}_M,\ \lfloor s_o/\Delta \rfloor = q} (e_o - s_o) > L$ \\
\texttt{shift\_start\_cap} & $\exists q:\ |\{o \in O:\ \lfloor s_o/\Delta \rfloor = q\}| > n$ \\
\texttt{assignment\_ban}, \texttt{group\_assignment\_ban} & $\exists o \in O:\ m_o = M$ \\
\texttt{dedicated\_machine} & $\exists o \in \mathrm{seq}_M:\ o \notin O$ \\
\texttt{class\_order\_machine}, \texttt{group\_order\_machine} & $\exists x \in P,\ y \in Q$, both on $M$: $s_x \geq s_y$ \\
\texttt{conditional\_class\_order} & $\exists x \in P,\ y \in Q:\ m_x = m_y$ ($= M$ if given) $\wedge\ s_x \geq s_y$ \\
\texttt{job\_completion\_order} & $\max_{o \in j_1} e_o \geq \max_{o \in j_2} e_o$ \\
\texttt{group\_completion\_order} & $\exists j \in J_1,\ j' \in J_2:\ C_j \geq C_{j'}$ \\
\texttt{group\_start\_order} & $\exists j \in J_1,\ j' \in J_2:\ F_j \geq F_{j'}$ \\
\texttt{forbidden\_transition} & $\exists$ consecutive $(x, y)$ in $\mathrm{seq}_M$: $\mathrm{attr}(x) = v_1 \wedge \mathrm{attr}(y) = v_2$ \\
\texttt{family\_setup} & $\exists$ consecutive $(x, y)$ in $\mathrm{seq}_M$: $\mathrm{attr}(x) \neq \mathrm{attr}(y) \wedge s_y < e_x + g$ \\
\texttt{max\_changes} & $|\{$consecutive $(x, y)$ in $\mathrm{seq}_M:\ \mathrm{attr}(x) \neq \mathrm{attr}(y)\}| > n$ \\
\texttt{campaign}, \texttt{job\_group\_block} & the operations of $O$ in $\mathrm{seq}_M$ do not form one unbroken block \\
\texttt{job\_max\_wait} & $\exists$ route-consecutive $(x, y)$ of job $u$: $s_y - e_x > w$ \\
\texttt{job\_min\_gap} & $\exists$ route-consecutive $(x, y)$ of job $u$: $s_y - e_x < g$ \\
\texttt{group\_no\_overlap} & $\exists x \neq y \in G:\ s_x < e_y \wedge s_y < e_x$ \\
\texttt{wip\_cap} & $\exists o \in O:\ |\{o' \in O:\ s_{o'} \leq s_o < e_{o'}\}| > n$ \\
\texttt{machine\_spread} & $|\{m_o:\ o \in O\}| > n$ \\
\bottomrule
\end{tabular}}
\caption{When each of the 27 rule types counts a violation (as in \texttt{repairbench/rules.py}). An operation $o$
has start $s_o$, end $e_o$, machine $m_o$, and value $\mathrm{attr}(o)$ of the attribute of the rule. Elements of the
rule: $O$, the operations it names (or one job $u$); $M$, its machine, and $\mathrm{seq}_M$, the operations on $M$ in
order of start; $P$, $Q$, the two sets of operations it orders; $j_1$, $j_2$ and $J_1$, $J_2$, its two jobs and its
two job groups; $G$, the operations that share one operator. $F_j$ and $C_j$ are the start and the end of job $j$.
Parameters: deadline $d$, release $r$, window or downtime $[t_1, t_2]$, shift length $\Delta$ (shift $q$), maximum
load $L$, maximum count $n$, minimum gap $g$, maximum wait $w$, attribute values $v_1$, $v_2$. The base checks and
the event checks are in \texttt{repairbench/checker.py}.}
\label{tab:ruleformulas}
\end{table}

\section{The LLM-Written Selector}
\label{app:selectors}

The selector is one Python function. Its inputs are the task (\texttt{env}), the current schedule \texttt{S}, its
violations \texttt{viol}, the scope size $k$ and a random generator. It returns a set of $k$ free operations.
The code is in the folder \texttt{selectors/} of the benchmark repository: \texttt{selector\_v2.py} is the version
that we evaluate, and \texttt{selector\_v1.py} is the first version.

\textbf{One case per rule type.} The LLM's code (867 lines) has one case for each of the 27
rule types. Each case finds the operations that cause a violation and marks the move that can fix it: earlier
(\texttt{e}), later (\texttt{l}) or to another machine (\texttt{m}). It then
adds the operations that must make room: for \texttt{e}, those ahead on the machine and in the job; for \texttt{m},
those in the same time span on the allowed machines. Broken rules are drawn at random, weighted by kind (the event 3,
deadlines 1.5, order rules and machine bans 1.2, other rules 1), and fill the scope one by one. After a failed round,
it frees other operations. Much of the code is
defensive: 17 \texttt{try}/\texttt{except} blocks, a 40\,ms time check and a simple fallback selector.

\clearpage
\section{Paired Comparison of the Methods}
\label{app:paired}

Table~\ref{tab:paired} compares \textsc{Scoped Repair} with each other method, run by run. Two runs are a pair when
they have the same task and the same seed. For each method, the table gives three counts: the runs that only one of
the two methods repairs, the makespan of the runs that both repair, and the runs where \textsc{Scoped Repair} finds a
valid schedule first. These are the numbers behind Figure~\ref{fig:results}b and~c and Figure~\ref{fig:time}b.

\begin{table}[H]
\centering
\small
\setlength{\tabcolsep}{2.4pt}
\begin{tabular}{@{}lccccc@{}}
\toprule
vs & only A/B & $p$ & $C_{\max}$ W/T/L & $p$ & faster \\
\midrule
CP-SAT          & 56 / 7   & $<$.001 & 89/17/130  & .003    & 230/236 \\
CP-SAT (heur.)  & 74 / 5   & $<$.001 & 111/13/94  & .31     & 210/218 \\
Standard LNS    & 204 / 1  & $<$.001 & 64/6/18    & $<$.001 & 74/88 \\
SA              & 146 / 0  & $<$.001 & 146/0/0    & $<$.001 & -- \\
\bottomrule
\end{tabular}
\caption{\textsc{Scoped Repair} against each method on the test set (333 runs), paired by task and seed. Only A/B: runs
repaired by \textsc{Scoped Repair} only / by the other method only; $p$: exact sign test. W/T/L: makespan of \textsc{Scoped
Repair} lower / equal / higher, on runs both repair; $p$: Wilcoxon signed-rank test. Faster: runs where \textsc{Scoped Repair}
reaches a valid schedule first, out of the runs both repair.}
\label{tab:paired}
\end{table}

\end{document}

%% file: preamble.tex
\documentclass[10pt]{article}

\usepackage{iftex}
\ifPDFTeX
  \usepackage[utf8]{inputenc}
  \usepackage[T1]{fontenc}
  \usepackage{lmodern}
  \usepackage{tgheros}
  
  \newcommand{\mediumfont}{\sffamily}
  \newcommand{\labelfont}{\sffamily}
\else
  \usepackage{lmodern}               %
  \usepackage[no-math]{fontspec}     %
  \newfontfamily\mediumfont{Geist}[Path=fonts/, Extension=.ttf, Scale=0.95,
    UprightFont=*-Medium, BoldFont=*-Bold]
  \newfontfamily\labelfont{Geist}[Path=fonts/, Extension=.ttf, Scale=0.95,
    UprightFont=*-Medium, BoldFont=*-Bold, LetterSpace=14]
\fi
\usepackage[top=2cm, bottom=2.2cm, left=2.5cm, right=2.5cm]{geometry}
\usepackage{amsmath}
\usepackage{amssymb}
\usepackage{amsfonts}
\usepackage{stmaryrd}  %
\usepackage{microtype}
\usepackage{url}

\usepackage{graphicx}
\usepackage{xcolor}
\usepackage{adjustbox}

\definecolor{primaryblue}{RGB}{20, 80, 160}
\definecolor{lightblue}{RGB}{220, 235, 250}
\definecolor{midblue}{RGB}{160, 200, 240}
\definecolor{accentorange}{RGB}{220, 100, 30}
\definecolor{lightorange}{RGB}{250, 225, 200}
\definecolor{lightgray}{RGB}{245, 245, 247}
\definecolor{medgray}{RGB}{210, 210, 215}
\definecolor{darkgray}{RGB}{80, 80, 80}
\definecolor{successgreen}{RGB}{40, 150, 80}
\definecolor{nodepurple}{RGB}{100, 80, 200}
\definecolor{nodecoral}{RGB}{200, 80, 60}
\definecolor{nodeteal}{RGB}{20, 140, 110}
\definecolor{nodeblue}{RGB}{30, 100, 200}
\definecolor{inkblue}{RGB}{18, 30, 54}      %

\usepackage{booktabs}
\usepackage{tabularx}
\usepackage{array}
\usepackage{enumitem}
\usepackage{algorithm}
\usepackage{algorithmic}

\newcolumntype{Y}{>{\centering\arraybackslash}X}
\setlist{leftmargin=1.5em, itemsep=2pt, topsep=2pt}

\usepackage{tikz}
\usetikzlibrary{arrows.meta, positioning, calc}

\usepackage{pgfplots}
\pgfplotsset{compat=1.17}
\usepgfplotslibrary{groupplots}

\usepackage{tcolorbox}
\tcbuselibrary{skins, breakable}

\tcbuselibrary{listings}
\definecolor{codebg}{RGB}{246, 246, 248}
\definecolor{codeframe}{RGB}{214, 214, 220}
\definecolor{codestr}{RGB}{40, 130, 70}
\definecolor{codecom}{RGB}{125, 125, 130}
\lstdefinelanguage{forge}{
  sensitive=true, alsoletter={_},
  morekeywords=[1]{rule,kpi,objective,maximize,minimize,unit},
  morekeywords=[2]{for,each,in,where,when,and,pair,on,consecutive,exists,local,within,by},
  morekeywords=[3]{must,never,prefer,penalize},
  morekeywords=[4]{start,end,overlap,max,min,sum,count,mean,const},
  morestring=[b]", morecomment=[l]{\#}}
\lstdefinelanguage{minizinc}{
  sensitive=true,
  morekeywords=[1]{constraint,solve,var,par,array,of,int,bool,set},
  morekeywords=[2]{forall,exists,where,in,sum,intersect,union},
  morestring=[b]", morecomment=[l]{\%}}
\lstdefinelanguage{json}{morestring=[b]", sensitive=true,
  morekeywords={true,false,null}}
\lstdefinelanguage{yaml}{morestring=[b]", morestring=[b]', morecomment=[l]{\#},
  sensitive=true, morekeywords={true,false,null}}
\lstdefinestyle{codebase}{basicstyle=\ttfamily\small, columns=fullflexible, keepspaces=true, upquote=true,
  showstringspaces=false, breaklines=true, stringstyle=\color{codestr},
  commentstyle=\color{codecom}\itshape, aboveskip=0pt, belowskip=0pt, xleftmargin=0pt}
\lstdefinestyle{code-plain}{style=codebase}
\lstdefinestyle{code-forge}{style=codebase, language=forge,
  keywordstyle=[1]\color{nodepurple}, keywordstyle=[2]\color{nodeteal},
  keywordstyle=[3]\color{accentorange}, keywordstyle=[4]\color{primaryblue}}
\lstdefinestyle{code-minizinc}{style=codebase, language=minizinc,
  keywordstyle=[1]\color{nodepurple}, keywordstyle=[2]\color{nodeteal}}
\lstdefinestyle{code-python}{style=codebase, language=Python, alsoletter={@},
  keywordstyle=\color{primaryblue},
  morekeywords=[2]{@rule,@kpi,@objective,@forge}, keywordstyle=[2]\color{nodepurple},
  emph={[1]must,never,prefer,penalize}, emphstyle={[1]\color{accentorange}},
  emph={[2]each,pair,local,consecutive,exists}, emphstyle={[2]\color{nodeteal}}}
\lstdefinestyle{code-bash}{style=codebase, language=bash, keywordstyle=\color{primaryblue}}
\lstdefinestyle{code-sql}{style=codebase, language=SQL, keywordstyle=\color{primaryblue}}
\lstdefinestyle{code-cpp}{style=codebase, language=C++, keywordstyle=\color{primaryblue}}
\lstdefinestyle{code-java}{style=codebase, language=Java, keywordstyle=\color{primaryblue}}
\lstdefinestyle{code-json}{style=codebase, language=json, keywordstyle=\color{primaryblue}}
\lstdefinestyle{code-yaml}{style=codebase, language=yaml, keywordstyle=\color{primaryblue}}
\newtcblisting{codebox}[2][]{listing engine=listings, listing only, enhanced, breakable,
  colback=codebg, colframe=codeframe, boxrule=0.4pt, arc=3pt,
  left=6pt, right=6pt, top=4pt, bottom=4pt, before skip=6pt, after skip=8pt,
  listing options={style=code-#2}, #1}

\usepackage{titlesec}
\usepackage{fancyhdr}

\titleformat{\section}{\mediumfont\fontsize{13}{16}\selectfont}{\color{primaryblue}\thesection}{0.9em}{\color{inkblue}}
\titleformat{\subsection}{\mediumfont\normalsize}{\color{primaryblue}\thesubsection}{0.9em}{\color{inkblue}}
\titleformat{\subsubsection}{\mediumfont\normalsize}{\color{primaryblue}\thesubsubsection}{0.9em}{\color{inkblue}}
\titlespacing*{\section}{0pt}{14pt}{6pt}
\titlespacing*{\subsection}{0pt}{10pt}{4pt}
\titlespacing*{\subsubsection}{0pt}{6pt}{3pt}

\usepackage{float}
\usepackage[section]{placeins}
\usepackage{etoolbox}
\pretocmd{\subsection}{\FloatBarrier}{}%
  {\PackageWarning{oplit}{Could not patch \string\subsection\space with \string\FloatBarrier}}

\usepackage[numbers,square,sort&compress]{natbib}

\usepackage{tocloft}

\usepackage{hyperref}
\hypersetup{colorlinks=true, linkcolor=primaryblue, urlcolor=primaryblue,
            citecolor=primaryblue, linktoc=all}

\usepackage{caption}
\newtcolorbox{examplebox}[2][]{%
  enhanced, breakable,
  colback=lightblue!22, colframe=primaryblue!28,
  boxrule=0.55pt, arc=5pt,
  left=7pt, right=7pt, top=7pt, bottom=7pt,
  title={#2},
  fonttitle=\bfseries\color{primaryblue},
  coltitle=primaryblue, #1
}

\newtcolorbox{figurebox}{%
  colback=white, colframe=medgray!80,
  arc=6pt, boxrule=0.4pt,
  left=6pt, right=6pt, top=8pt, bottom=6pt,
  width=\linewidth
}

\renewenvironment{abstract}{\par\small\color{black!85}\setlength{\parindent}{0pt}\setlength{\parskip}{5pt}}{\par}

%% file: figures/figstyle.tex
\definecolor{fgAcc}{HTML}{2463C4}    %
\definecolor{fgMid}{HTML}{7AA7EA}    %
\definecolor{fgNavy}{HTML}{12356B}   %
\definecolor{fgPale}{HTML}{E2ECFB}   %
\definecolor{fgPaler}{HTML}{F2F6FE}  %
\definecolor{fgShadowA}{HTML}{D5DAE2}
\definecolor{fgShadowB}{HTML}{E6E9EE}
\definecolor{fgInk}{HTML}{1B2330}    %
\definecolor{fgMute}{HTML}{6F7B8C}   %
\definecolor{fgGreen}{HTML}{3C7A3A}
\definecolor{fgRed}{HTML}{B2182B}

\tikzset{
  fg icon/.store in=\fgIcon, fg icon=fgAcc,
  fgfig/.style={x=1cm, y=1cm, font=\sffamily\footnotesize, line cap=round, line join=round},
  fgtitle/.style={font=\sffamily\bfseries\small, text=fgAcc, inner sep=0pt},
  fgname/.style={font=\sffamily\bfseries\footnotesize, text=fgInk, inner sep=0pt},
  fgnote/.style={font=\sffamily\itshape\scriptsize, text=fgMute, align=center, inner sep=0pt},
  fglabel/.style={font=\sffamily\itshape\scriptsize, text=fgAcc, inner sep=2pt},
  fgflow/.style={-{Stealth[length=5pt, width=4pt]}, draw=fgAcc, line width=0.7pt},
  fgstep/.style={draw=fgAcc, fill=white, line width=0.6pt, dash pattern=on 2.5pt off 1.5pt, rounded corners=3pt},
  fgframe/.style={draw=fgAcc, fill=fgPaler, line width=0.6pt, rounded corners=4pt},
  fgbadge/.style={circle, fill=fgNavy, text=white, font=\sffamily\bfseries\scriptsize, inner sep=0pt,
    minimum size=11pt},
}

\tikzset{
  fgspeech/.pic={
    \fill[\fgIcon, rounded corners=1.6pt] (-0.30,-0.14) rectangle (0.30,0.28);
    \fill[\fgIcon] (-0.17,-0.13) -- (-0.20,-0.30) -- (-0.02,-0.13) -- cycle;
    \foreach \y/\w in {0.15/0.34, 0.06/0.34, -0.03/0.20}
      \draw[white, line width=0.9pt] (-0.17,\y) -- ++(\w,0);
  },
  fgsparkle/.pic={
    \fill[\fgIcon] (-0.08,0.30) .. controls (-0.06,0.06) .. (0.16,0.04) .. controls (-0.06,0.02) .. (-0.08,-0.22)
      .. controls (-0.10,0.02) .. (-0.32,0.04) .. controls (-0.10,0.06) .. cycle;
    \fill[\fgIcon] (0.20,0.30) .. controls (0.21,0.21) .. (0.30,0.20) .. controls (0.21,0.19) .. (0.20,0.10)
      .. controls (0.19,0.19) .. (0.10,0.20) .. controls (0.19,0.21) .. cycle;
  },
  fggear/.pic={
    \foreach \a in {0,45,...,315}
      \fill[\fgIcon, rotate=\a] (-0.065,0.17) rectangle (0.065,0.29);
    \fill[\fgIcon] (0,0) circle (0.22);
    \fill[white] (0,0) circle (0.09);
  },
  fgcheck/.pic={
    \fill[\fgIcon, rounded corners=2.5pt] (-0.26,-0.26) rectangle (0.26,0.26);
    \draw[white, line width=1.5pt] (-0.13,0.0) -- (-0.03,-0.11) -- (0.14,0.11);
  },
  fgshield/.pic={
    \fill[\fgIcon] (0,0.30) -- (0.25,0.21) -- (0.25,0.02) .. controls (0.25,-0.16) .. (0,-0.30)
      .. controls (-0.25,-0.16) .. (-0.25,0.02) -- (-0.25,0.21) -- cycle;
    \draw[white, line width=1.4pt] (-0.11,0.0) -- (-0.02,-0.09) -- (0.12,0.09);
  },
  fgclock/.pic={
    \draw[\fgIcon, line width=1.4pt] (0,0) circle (0.24);
    \fill[\fgIcon] (-0.05,0.27) rectangle (0.05,0.33);
    \draw[\fgIcon, line width=1.3pt] (0,0.13) -- (0,0) -- (0.09,-0.06);
  },
  fgwarn/.pic={
    \fill[\fgIcon, rounded corners=1.2pt] (-0.30,-0.24) -- (0.30,-0.24) -- (0,0.28) -- cycle;
    \draw[white, line width=1.3pt] (0,0.10) -- (0,-0.06);
    \fill[white] (0,-0.14) circle (0.025);
  },
  fglist/.pic={
    \foreach \y in {0.17, 0, -0.17} {
      \fill[\fgIcon] (-0.28,\y-0.045) rectangle (-0.19,\y+0.045);
      \fill[\fgIcon] (-0.12,\y-0.035) rectangle (0.28,\y+0.035);
    }
  },
  fggantt/.pic={
    \foreach \x/\w/\y/\c in {-0.55/0.32/0.17/fgMid, -0.18/0.22/0.17/fgMid, 0.09/0.46/0.17/fgMid,
                             -0.48/0.30/0.0/fgMid, -0.13/0.30/0.0/fgNavy, 0.22/0.33/0.0/fgMid,
                             -0.55/0.18/-0.17/fgMid, -0.32/0.40/-0.17/fgNavy, 0.13/0.42/-0.17/fgMid}
      \fill[\c] (\x,\y-0.06) rectangle ++(\w,0.12);
  },
  fgcode/.pic={
    \draw[\fgIcon, line width=1.6pt] (-0.12,0.17) -- (-0.29,0) -- (-0.12,-0.17);
    \draw[\fgIcon, line width=1.6pt] (0.12,0.17) -- (0.29,0) -- (0.12,-0.17);
    \draw[fgNavy, line width=1.6pt] (-0.05,-0.22) -- (0.05,0.22);
  },
  fggraph/.pic={
    \draw[fgMid, line width=1pt] (-0.22,0.15) -- (0.20,0.19) -- (0,-0.19) -- cycle (0,-0.19) -- (0.24,-0.16);
    \foreach \x/\y/\r/\c in {-0.22/0.15/0.085/\fgIcon, 0.20/0.19/0.085/\fgIcon, 0/-0.19/0.085/\fgIcon,
                             0.24/-0.16/0.06/fgNavy}
      \fill[\c] (\x,\y) circle (\r);
  },
  fglock/.pic={
    \fill[\fgIcon, rounded corners=0.8pt] (-0.11,-0.12) rectangle (0.11,0.04);
    \draw[\fgIcon, line width=1.1pt] (-0.065,0.04) -- (-0.065,0.10) arc (180:0:0.065) -- (0.065,0.04);
  },
}